\documentclass[11pt]{article}

\usepackage[margin=1in]{geometry}
\usepackage[T1]{fontenc}
\usepackage[utf8]{inputenc}
\usepackage{lmodern}
\usepackage{enumitem}
\usepackage{microtype}
\usepackage{xurl}
\usepackage{tabularx}
\usepackage{booktabs}
\usepackage{array}
\usepackage[hidelinks]{hyperref}

\title{How Much of a Weight-Space Edit's Gain Does an Inference Configuration Recover? A Preregistered Check on Qwen3.5-0.8B}
\author{Theodore O. Cochran\\AI for Altruism\\\href{mailto:theo@ai4altruism.org}{theo@ai4altruism.org}}
\date{}

\begin{document}
\maketitle

\begin{abstract}
MIT CSAIL researchers reported in November 2026 that GPT-6 Astra, editing the small reasoning model Qwen3.5-0.8B without training, raised its MATH-500 accuracy from 7.9 to 48.1 percent in thinking mode. The authors attribute the gain to repairing reasoning loops. Their evaluation did not report the model with thinking off, which is its default mode. We preregistered and ran that comparison. Both of the authors' thinking-on scores reproduced. With thinking off, under the authors' own non-thinking evaluation profile, the unedited model reached 43.4 percent, recovering about four-fifths of the gain we reproduced. The edited model with thinking on stayed ahead by more than our preregistered margin, but it generated about six times as many tokens per answer. With thinking off, the edited and unedited models were statistically equivalent within that margin. Other groups that ran the same comparison also recovered most of the gain. How far ahead the edited model stays varies from study to study, and the gap nearly closes when the unedited model gets the same output limit. Our finding that the lead exceeds the margin therefore applies to the configuration and run we tested. On several other benchmarks the edit keeps a larger lead. On MATH-500, most of the reported improvement can be had by changing how the model is run, without modifying its weights.
\end{abstract}

\section{Introduction}  
On 2 November 2026, Takehi, Teoh, Zhang and Khattab of MIT CSAIL described \emph{weight-space programming}: a frontier language model reading and writing the raw weights of another network, with no gradient training [1]. In their largest demonstration, GPT-6 Astra worked in a Python session holding the weights of Qwen3.5-0.8B, with a set of practice math problems to test edits on. It found that the model rarely finished its answers, traced the looping to similar repetition directions in layers 15 and 19, and subtracted six times the projection onto each layer's direction from 64 output columns of that layer's MLP. The edit targeted 131,072 weights, of which 130,188 differ after rounding to bfloat16 [2]. Under the same sampling settings, MATH-500 accuracy rose from 7.9 to 48.1 percent [1].

The authors were explicit about what the edit does. They describe it as repairing reasoning loops, not teaching new mathematics, and they report the matching negative result: editing Gemma 3 270M, a model that rarely loops, barely moved its math score. In their words, editing ``could remove an obstacle that hid an ability, but it could not add an ability the model lacked'' [1]. This report does not dispute that account. It asks a different question, about evaluation: how much of the measured improvement could be had without editing at all, by changing how the model is run?

Two facts in the authors' materials made that question worth answering. Their evaluation ran Qwen in thinking mode with a 32,768-token limit, and under those settings the unedited model ran out the limit on 93 percent of MATH-500 answers [1]. And Qwen's model card states that the 0.8B model ``operates in non-thinking mode by default,'' warns that in thinking mode it ``is more prone to entering thinking loops compared to other Qwen3.5 models,'' and recommends tuning the sampling parameters and watching for such loops [3]. The authors' evaluation code defines a non-thinking profile, with the comment that thinking ``looped at 0.8B,'' but their results table has no entry for it [1, 2]. That reasoning models can be effective without thinking, particularly under a token budget, was already known [4].

This report is therefore a completeness check on an evaluation baseline. Its result bears on how large the edit's effect looks, not on whether the edit repairs the loops. It covers the highest-scoring released Qwen edit, the authors' run p50c [2], and one benchmark, MATH-500. Others ran the same comparison independently, some of them before us, and Section 4 sets their results beside ours. What this report adds is a public registration with decision rules fixed in advance, a test of equivalence, an analysis of which answers finish, and the full outputs.

\section{Method}  
\textbf{Preregistration.} The design, analysis and decision rules were registered on OSF on 6 November 2026 at 14:19 UTC, before any thinking-off output was graded, on OSF's AsPredicted template [5]. The frozen generation, grading and analysis code is deposited with the registration as a zip; the registration records its hash and the hash of every file in it, and the copy downloaded from the registration's archive matched them. A pilot ran beforehand and is disclosed in the registration: the thinking-on conditions on 100 problems at one sample each, which reproduced the authors' numbers, and thinking-off on five problems per model, checked only for format and never graded. The registration says that no thinking-off result had been seen, because neither the authors nor the model card reported one. We had not seen any, but by their own dates at least six already existed: from Coletti [6], hedwigai [7], Damien [8] and Toledo [9] on 3 November, from Anjum [10], on 100 problems, on 5 November, and from Xu [11] on 6 November, about two and a half hours before the registration. These are upload, commit or page dates, except Toledo's, which is the date of the run, and we did not establish when each result became public. De Winter [12] had also shown by 5 November that most of the gain can be recovered without editing, by a different route: keeping thinking on and making the model answer at a token budget. Section 4 discusses that result. We learned of all of these in December, after version 2 of this report. The comparison was registered without knowledge of its outcome, but it was not the first.

\textbf{Models and data.} The unedited model was Qwen/Qwen3.5-0.8B at revision \nolinkurl{2fc0636}. The edited model was the authors' released checkpoint, RikiyaT/Qwen3.5-0.8B-weight-space-programming at revision \nolinkurl{d1671a1}. Before running, we verified that the edited model differs from the unedited one in exactly the two edited tensors, that each matches the hash of the checkpoint the authors evaluated, and that the authors' edit script rebuilds the edit bit for bit. The benchmark was MATH-500, the 500-problem subset of MATH [13] introduced by Lightman et al. [14], at revision \nolinkurl{6e4ed1a} of the HuggingFaceH4 copy.

\textbf{Conditions.} Four conditions crossed model and mode, each on all 500 problems at 4 samples per problem, 8,000 answers in all:

\begin{center}\small\renewcommand{\arraystretch}{1.15}
\begin{tabularx}{\linewidth}{>{\raggedright\arraybackslash\hsize=1.700\hsize}X>{\raggedright\arraybackslash\hsize=0.650\hsize}X>{\raggedright\arraybackslash\hsize=0.650\hsize}X}
\toprule
 & \textbf{Unedited model} & \textbf{Edited model} \\
\midrule
Thinking on: temperature 0.6, top-p 0.95, top-k 20, presence penalty 1.5, at most 32,768 tokens & Condition 1 & Condition 2 \\
Thinking off: temperature 0.7, top-p 0.8, top-k 20, presence penalty 1.5, at most 8,192 tokens & Condition 3 & Condition 4 \\
\bottomrule
\end{tabularx}
\end{center}

Both configurations are profiles from the authors' evaluation code [2], where they are named think35 and nothink35. The code describes them as the model card's benchmark settings. The card lists these sampling parameters for its vision-language benchmarks. For its language benchmarks it gives temperature 1.0, and it also recommends temperature 1.0 for ordinary text in both modes, with top-p 1.0 and presence penalty 2.0 when thinking is off [3]. It suggests output limits of 32,768 tokens, or 81,920 for difficult mathematics. The 8,192-token limit is the authors' choice. Throughout, ``thinking off'' means the authors' non-thinking profile, not every possible non-thinking configuration.

The prompt and grader are the authors': the problem followed by ``Please reason step by step, and put your final answer within \textbackslash{}boxed\{\},'' graded by extracting the last boxed answer and comparing it with the reference using Math-Verify 0.9.0 [15]. Before any run, the grader marked 400 of 400 of the authors' released samples exactly as they had. Generation used vLLM 0.33.0 [16] in bfloat16 on one NVIDIA A40, with sampling seed 0. vLLM's own top-k and top-p sampler replaced FlashInfer's, which needs a compiler the machine lacked; the sampling settings are unchanged, and the registration states this.

\textbf{Analysis.} A problem's score is the mean of its four samples, and each comparison is paired by problem. Each comparison yields one of four readings fixed in advance, against a margin of 5 percentage points: (a) ahead by more than the margin, (b) equivalent within it, (c) behind by more than it, or (d) inconclusive. Readings (a) and (c) are one-sided paired t-tests against the margin at alpha .05. Reading (b) is the two one-sided tests procedure (TOST) for equivalence [17] at the same alpha. Each reading is the same as the 90 percent t interval lying wholly above, inside or below the margin.

The primary comparison is condition 2 minus condition 3, the edited model in thinking mode against the unedited model with thinking off. The secondary is condition 4 minus condition 3, the edit's effect with thinking off. Reproduction succeeds if conditions 1 and 2 each lie within 5 points of the authors' 7.9 and 48.1.

The 5-point margin was set before the run on practical grounds, as the largest difference at which two configurations would count as interchangeable on this benchmark: one-eighth of the 40-point gain under examination. Separately, as a planning check, the authors' released per-problem results implied a 90 percent interval half-width near 2.8 points, which is narrower than the margin. That is a statement about precision, not a power calculation. Section 3 reports how the readings change at other margins. Intervals described as bootstrap are 95 percent percentile intervals from 10,000 resamples of problems and are descriptive only.

\textbf{Exploratory condition.} After registering, we learned that the authors' thinking temperature of 0.6 is below the 1.0 that the model card recommends for thinking on text tasks [3], and that reasoning models loop more at low temperature [18]. Before any registered output was graded, we declared one exploratory condition, E1: the unedited model in thinking mode at temperature 1.0, otherwise identical to condition 1. The declaration was committed and posted publicly to the registration's OSF component on 7 November. E1 added 2,000 answers, for 10,000 in all. It is not part of the registered plan, and every comparison involving it is exploratory.

\textbf{Post hoc analyses.} Section 3 also reports analyses added in response to review, after all results were known: the interaction between edit and mode, the readings at other margins, accuracy split by whether an answer finished, a score that counts every cut answer as wrong, a check for looping in answers cut at the limit, and the length of generations. Section 4 applies the registered rule to other studies' released scores. They are descriptive and are labeled as post hoc where they appear.

\section{Results}  
All four registered conditions and E1 completed, with no generation lost or excluded.

\begin{center}\small\renewcommand{\arraystretch}{1.15}
\begin{tabularx}{\linewidth}{>{\raggedright\arraybackslash\hsize=1.700\hsize}X>{\raggedright\arraybackslash\hsize=0.767\hsize}X>{\raggedright\arraybackslash\hsize=0.767\hsize}X>{\raggedright\arraybackslash\hsize=0.767\hsize}X}
\toprule
\textbf{Condition} & \textbf{Accuracy} & \textbf{Answers cut at the limit} & \textbf{Mean tokens per answer} \\
\midrule
1. Unedited, thinking on & 7.75\% & 92.9\% & 30,908 \\
2. Edited, thinking on & 51.25\% & 30.6\% & 21,671 \\
3. Unedited, thinking off & 43.40\% & 31.4\% & 3,702 \\
4. Edited, thinking off & 45.00\% & 31.1\% & 3,736 \\
E1. Unedited, thinking on, temperature 1.0 (exploratory) & 18.95\% & 80.8\% & 29,523 \\
\bottomrule
\end{tabularx}
\end{center}

Differences are computed from unrounded values. Our own accuracies are given to two decimal places, and most other figures to one.

\textbf{Reproduction.} Both thinking-on conditions reproduced the authors' results: 7.75 percent against their 7.9, and 51.25 against their 48.1. The share of answers cut at the limit also matched, 92.9 and 30.6 percent against their 93 and 33.

\textbf{Primary comparison: reading (a).} The edited thinking-on configuration led the unedited thinking-off configuration by 7.85 points, with a 90 percent interval of 5.79 to 9.91 (bootstrap 5.45 to 10.35). The whole interval lies above the 5-point margin, so the registered reading is (a). The reading depends on the margin (post hoc): it would also be (a) at a 2.5-point margin, inconclusive at 7.5 points, and equivalence at 10 points.

\textbf{Secondary comparison: reading (b).} With thinking off, the edited and unedited models were statistically equivalent within the 5-point margin: a difference of 1.60 points, with a 90 percent interval of minus 0.27 to 3.47. At a 2.5-point margin this comparison would be inconclusive (post hoc).

\textbf{The edit's effect differs across configurations (post hoc).} Paired by problem, the edit raised accuracy by 43.5 points in the tested thinking-on configuration and by 1.6 points in the tested non-thinking configuration. The difference between those two effects, an edit-by-configuration interaction, is 41.9 points, with a 95 percent interval of 37.9 to 45.9 (bootstrap 37.9 to 46.0).

\textbf{How much of the gap thinking-off recovers.} The unedited thinking-off configuration recovered 82 percent of the accuracy gap between the unedited and edited thinking-on configurations, (43.40 minus 7.75) divided by (51.25 minus 7.75), with a bootstrap interval of 77 to 87 percent.

\textbf{Finishing and accuracy (post hoc).} Across conditions, an answer cut at the limit was almost never correct, between 0.3 and 1.0 percent. Accuracy therefore tracked how often answers finished. In the unedited thinking-on configuration only 7.1 percent of answers finished, and every one of those was correct. The edited thinking-on and the unedited thinking-off configurations finished about the same share of answers, 69.3 and 68.7 percent. They differ in accuracy among finished answers, 73.7 against 63.1 percent. Completion rates alone therefore do not account for the difference in accuracy. The finished subsets need not contain the same problems, though, so the difference in accuracy among finished answers is descriptive and does not show that one configuration is more capable on comparable problems.

\begin{center}\small\renewcommand{\arraystretch}{1.15}
\begin{tabularx}{\linewidth}{>{\raggedright\arraybackslash\hsize=1.700\hsize}X>{\raggedright\arraybackslash\hsize=0.825\hsize}X>{\raggedright\arraybackslash\hsize=0.825\hsize}X>{\raggedright\arraybackslash\hsize=0.825\hsize}X>{\raggedright\arraybackslash\hsize=0.825\hsize}X}
\toprule
\textbf{Condition} & \textbf{Finished} & \textbf{Cut at the limit} & \textbf{Correct among finished} & \textbf{Correct among cut} \\
\midrule
1. Unedited, thinking on & 142 & 1,858 & 142 & 13 \\
2. Edited, thinking on & 1,387 & 613 & 1,022 & 3 \\
3. Unedited, thinking off & 1,373 & 627 & 866 & 2 \\
4. Edited, thinking off & 1,379 & 621 & 894 & 6 \\
E1. Unedited, thinking on, temperature 1.0 & 385 & 1,615 & 371 & 8 \\
\bottomrule
\end{tabularx}
\end{center}

Each condition has 2,000 answers. A cut answer is scored correct when a boxed answer it wrote before reaching the limit matches the reference.

\textbf{Counting every cut answer as wrong (post hoc).} Some studies score an answer cut at the limit as wrong even if it had already written a correct boxed answer. Under that rule the four conditions score 7.10, 51.10, 43.30 and 44.70 percent. The primary difference is 7.80 points (90 percent interval 5.73 to 9.87), the secondary is 1.40 (minus 0.46 to 3.26), and thinking off recovers 82.3 percent of the gap (bootstrap 77 to 88). The readings do not change.

\textbf{What cut-off answers look like (post hoc).} To check whether unfinished answers were loops, we applied the looping criterion of Pipis et al. [18]: an answer loops if some sequence of 30 tokens appears in it at least 20 times. Tokens were counted with the generating model's own tokenizer. In the unedited thinking-on configuration, 97.0 percent of answers cut at the limit met the criterion (1,803 of 1,858), against 4.9 percent of finished answers. Among cut-off answers from the edited thinking-on configuration, 73.9 percent met it; so did 27.6 percent of its finished answers, which repeat at length and still reach an answer. Among cut-off answers from the unedited thinking-off configuration, only 12.4 percent met it, which suggests that highly repetitive output was much less prevalent there than in the unedited thinking-on configuration. The criterion does not establish whether the remaining generations would eventually have produced correct answers. A separate check of our own, by compression ratio, gave similar shares: 98.6, 63.5 and 10.5 percent of cut-off answers in the same three configurations had a last 8,000 characters that compressed with zlib to under 15 percent of their size, a threshold set after the accuracy results were known and before the answer texts were examined.

\textbf{Shorter limits, retrospective (post hoc).} Regrading each thinking-on answer at its first 4,096, 8,192 and 16,384 tokens, a prefix analysis of the same generations rather than new runs, gave 3.2, 5.7 and 7.3 percent for the unedited model and 7.2, 14.0 and 28.4 percent for the edited model.

\textbf{Exploratory temperature condition.} At temperature 1.0 the unedited model in thinking mode scored 18.95 percent, 11.2 points above the same model at 0.6 (90 percent interval 9.4 to 13.0). But 80.8 percent of its answers still ran to the limit. It recovered 26 percent of the gap (bootstrap 21 to 30 percent) and stayed 32.3 points below the edited model and 24.5 points below thinking off.

\section{Discussion}  
The released weight edit produces a large improvement under the thinking-enabled evaluation configuration, consistent with the original authors' findings. An alternative inference configuration, however, approaches much of that benchmark performance without modifying the model's weights. With thinking off under the authors' non-thinking profile, the unedited model recovers 82 percent of the accuracy gap between the unedited and edited thinking-on configurations. The edited thinking-on configuration keeps a 7.85-point advantage over that alternative. With thinking off, the edit's effect is 1.60 points, within the preregistered equivalence margin. On MATH-500, the edit's measured benefit is concentrated in the tested thinking-enabled configuration, with no practically meaningful improvement detected under the tested non-thinking configuration.

The 7.85-point gap should not be read as the edit's own contribution. The two configurations differ in weights, mode, temperature, top-p and token limit at once, so the design does not partition the gap among those factors. What the design does show is the interaction: the edit produces approximately 43 points of improvement in the tested thinking-on configuration and approximately 2 points in the tested non-thinking configuration.

The gap also has a cost. The edited thinking-on configuration generated 5.9 times as many tokens per answer as the unedited thinking-off configuration, 21,671 against 3,702, for its 7.85-point advantage. Token counts are not a direct measure of compute cost, but for a user choosing how to run this model, the accuracy-length tradeoff is the practical result.

Raising the thinking temperature to the model card's recommended value helps much less. Others found the same: at temperature 1.0 the unedited model scored 18.1 percent for Damien [8] and, with an 81,920-token limit, 22.3 percent for Toledo [9]. Damien also ran the edited model at temperature 1.0, which we did not. It fell to 28.0 percent, so the edit's gain over the unedited model at that temperature was 9.8 points. Giraldo Márquez and Gómez [19] found the same pattern on 100 problems, with a gain of 11.0 points at temperature 1.0 against 43.5 at 0.6. The size of the edit's effect in thinking mode therefore also depends on the sampling temperature. Our result fits Pipis et al.'s finding that higher temperature reduces looping by promoting exploration without fixing its cause, so that ``temperature is a stopgap rather than a holistic solution'' [18].

For evaluation practice, the lesson is about baselines. A gain measured in a configuration the model's own documentation warns tends to loop should be reported alongside the model's default mode. The share of answers cut at the limit, which the authors did report, signals when this matters. Here, with nine in ten answers unfinished and the unfinished ones almost never correct, measured accuracy depended strongly on whether answers completed. The loop check supports the authors' account: in unedited thinking mode, nearly all of the unfinished answers were repetitive loops.

After the first version of this report on 8 November, the authors added a response to comments to their post [1]. On the Qwen experiment, they write that their question was whether the weights behind the model's reasoning loops can be found and fixed, in a setting where the model loops. Turning thinking off, they add, ``does not fix the weights. It avoids the loops by not using the mode that has them.'' We agree, and nothing in this report contradicts it. The two results answer different questions. Theirs is whether an edit can repair the loops, and our reproduction of their thinking-on scores supports that it can. Ours is how much of the reported gain the model's default mode already delivers, and on MATH-500 the answer is most of it. Both belong in the record, because the headline figure of 7.9 to 48.1 percent, read alone, suggests a gain of 40 points available from this model.

\textbf{The same comparison in other studies.} Others have run the unedited model with thinking off, several of them before us. The table lists the studies we found that used all 500 problems and the authors' non-thinking profile with its 8,192-token limit. They include papers, model cards, a blog post and code repositories, and there may be more. Many share our checkpoint, prompt, grader and seed, so they are closer to repeated runs of one evaluation than to independent evidence, and we do not pool them.

\begin{center}\small\renewcommand{\arraystretch}{1.15}
\begin{tabularx}{\linewidth}{>{\raggedright\arraybackslash\hsize=1.700\hsize}X>{\raggedright\arraybackslash\hsize=0.860\hsize}X>{\raggedright\arraybackslash\hsize=0.860\hsize}X>{\raggedright\arraybackslash\hsize=0.860\hsize}X>{\raggedright\arraybackslash\hsize=0.860\hsize}X>{\raggedright\arraybackslash\hsize=0.860\hsize}X}
\toprule
\textbf{Study, date} & \textbf{Samples} & \textbf{Unedited, off} & \textbf{Edited, off} & \textbf{Edited, on} & \textbf{Lead} \\
\midrule
Coletti [6], 3 Nov. & 4 & 45.8 & 43.6 & 50.2 & 4.3 \\
hedwigai [7], 3 Nov. & 4 & 43.6 & 45.2 &  &  \\
Damien [8], 3 Nov. & 4 & 44.5 & 44.3 & 51.3 & 6.8 \\
Xu [11], 6 Nov. & 1 & 45.8 & 44.4 & 49.7 & 3.9 \\
Giraldo Márquez and Gómez [19], 6 Nov. & 1 & 44.8 &  &  &  \\
Hardani [20], 7 Nov. & 4 & 42.8 &  &  &  \\
This report, 8 Nov. & 4 & 43.40 & 45.00 & 51.25 & 7.85 \\
Shechter [21], 22 Nov. & 4 & 43.7 & 43.2 & 51.0 & 7.4 \\
Yang et al. [22], 26 Nov. & 4 & 43.3 &  & 51.7 & 8.4 \\
Liu et al. [23], 4 Dec. & 2 & 45.4 &  & 50.4 & 5.0 \\
Ambar [24], 10 Dec. & 4 & 45.4 &  & 51.2 & 5.8 \\
Pacifico [25], 10 Dec. & 2 & 46.0 &  &  &  \\
\bottomrule
\end{tabularx}
\end{center}

Entries are percent correct as each study reports them, with thinking off or on. Dates are the sources' own: an upload or commit date for Coletti, Damien, Xu, Giraldo Márquez and Gómez, Shechter and Pacifico, and the date on the page, report or preprint for the others. An empty cell means that the study did not run that condition on all 500 problems or did not test the released edit there. ``Samples'' counts answers per problem with thinking off. ``Lead'' is the edited model with thinking on, at 32,768 tokens, minus the unedited model with thinking off, in points. For Xu, Yang et al. and Liu et al. it is our subtraction. Xu's edited score with thinking on averages three seeds, and Liu et al. tested their own reconstruction of the edit. Hardani's report gives the temperature, top-p and token limit of the non-thinking runs, which match the profile, but not top-k or presence penalty.

\textbf{The size of the lead varies between runs.} The unedited scores agree closely, from 42.8 to 46.0 percent, and in every study that ran both sides, thinking off recovers most of the gain. The lead that remains runs from 3.9 to 8.4 points, and ours is near the top. Four other studies release per-problem scores for both sides, so we applied our registered rule to them (post hoc). Shechter's scores give reading (a), as ours do. Coletti's, Damien's and Ambar's are inconclusive at the 5-point margin, with 90 percent intervals of 2.3 to 6.4, 4.7 to 8.8 and 3.8 to 7.8. These are our own t intervals, paired by problem, and can differ slightly from the bootstrap intervals that the studies report. Paired by problem, our lead is 3.5 points larger than Coletti's (95 percent interval 0.8 to 6.2), although both runs used the same weights, problems and sampling settings. That the edited model leads at this limit is well supported. Our registered reading stands as the result of our run.

\textbf{A longer limit nearly closes the gap.} Three studies repeated the non-thinking profile with the 32,768-token limit that thinking mode has. The unedited model rose to 48.6 percent in Yang et al., 49.9 in Damien's runs and 50.2 in Ambar's. The edited model's lead fell to 3.1 points in Yang et al. (95 percent interval 0.6 to 5.6, counting every cut answer as wrong), 1.5 in Damien's runs (minus 1.2 to 4.1) and 1.0 in Ambar's (minus 1.4 to 3.4), where the last two intervals are again ours. Under our registered rule, Damien's and Ambar's scores both read as equivalent (post hoc). Even with equal limits the edited model used 2.8 times as many tokens per answer in Ambar's runs. The sampling settings matter too. With the settings that the model card recommends for non-thinking text, Ambar measured 45.6 percent, 5.6 points behind the edited model, and Toledo measured 44.0, counting as wrong the answers that the grader could not decide.

\textbf{With thinking off, the edit does little.} At 8,192 tokens the edit's effect with thinking off was 1.6 points in our run and in hedwigai's, minus 0.2 in Damien's, minus 0.5 in Shechter's, minus 1.4 in Xu's single-sample runs and minus 2.2 in Coletti's. The four with per-problem scores all read as equivalent under our rule. Coletti's 95 percent interval, minus 4.3 to minus 0.1, excludes zero, which shows that a difference can be detectable and still fall within the margin. Two studies tested other configurations. Under greedy decoding with a 2,048-token limit, Syed [26] found an effect of minus 3.8 points (p = .07). At 32,768 tokens, Yang et al. found an effect of plus 3.7 points (95 percent interval 1.0 to 6.5), but only on the 426 problems where all four of the unedited model's thinking-on answers were cut. Among answers that both models finished, the effect was minus 0.6 (minus 3.6 to 2.5), so the gain there came from finishing more answers.

\textbf{Forced answers.} Another way to avoid the loops without editing is to keep thinking on, stop it at a budget and make the model answer, a method known as budget forcing [27]. The result depends on how the answer is requested. In a repository commit dated 5 November, de Winter [12] stopped thinking at 8,192 tokens, supplied the opening of a boxed answer and allowed 48 more tokens. The unedited model scored 46.4 percent on each of two seeds, and our regrading of the released answers agrees. Shechter, with a similar cue, obtained 50.2 percent at the same budget, but 32.6 when the thinking was closed without one. Yang et al. obtained 33.4 percent without a cue. Hong and Jang [28] let thinking run to 32,768 tokens, then allowed 4,096 tokens for an answer and, if none could be extracted, 64 more after a boxed cue. The unedited model scored 34.3 percent without the cue and 55.4 with it, above the 49.6 they measured for the released edit unforced. When both models are forced, MIT's released edit stays ahead of the unedited model in Hong and Jang's runs, and in Shechter's by 3.4 points at 8,192 tokens and 8.7 at 32,768. The edit therefore does more than rescue runs that reach the limit.

Across these studies, one finding on MATH-500 is reproducible: a change of inference configuration recovers most of the thinking-on gain. The conclusion that the remaining lead exceeds 5 points is not as stable, because it depends on the particular run and evaluation configuration. Both 82 percent and 7.85 points should therefore be read as the result of one run of one configuration.

\textbf{What this does not settle.} Five limits apply.

First, as above, the primary comparison changes several factors at once and does not isolate the edit's contribution to the remaining gap.

Second, we tested only the authors' non-thinking profile, at its 8,192-token limit. About 31 percent of non-thinking answers reached that limit, and few of those were highly repetitive. The studies above show that a longer limit raises non-thinking accuracy and narrows the gap, and that the model card's recommended text settings give a different result again.

Third, our runs concern MATH-500 only, and thinking off does less well elsewhere. The authors also report large gains on GSM8K and on IFEval, a test of instruction following [1, 2]. With the same 32,768-token limit in both modes, Ambar found that the edited model led by 10.2 points on GSM8K, 7.8 on IFEval and 5.4 on a fixed subset of 1,000 MMLU-Pro questions, against 1.0 on MATH-500. At 8,192 tokens, Coletti found leads of 10.5 points on GSM8K and 9.2 on IFEval, where thinking off still recovered 81 and 79 percent of the gain. Liu et al. and Halloran [29] report leads on GSM8K of 9.5 and 13.0 points. On MMLU-Pro math, Yang et al. found that thinking off recovered 56 percent of the gain, or 77 percent when every cut answer counts as wrong.

Fourth, the check covers one released edit on one model. It does not measure how reliably Astra finds a useful edit. Liu et al. found that few attempts by other models succeed. On three other editing tasks, 4 of 69 runs by twelve editors passed every numeric gate. In a pilot on this looping problem, 2 of 10 runs did, and neither passed the strict audit. Astra was not among the editors, so its own success rate remains unknown. Later edits of the same model score higher [26, 30], and our figures do not apply to them.

Fifth, vLLM sampling is not bitwise deterministic, and our software versions differ from the authors'. The reproduction margins absorbed that difference here, but exact per-answer agreement with the authors' runs should not be expected. The loop check, though it uses a published criterion, was applied only after the results were known.

\section{Deviations from the registration}  
None in the registered conditions, analysis or decision rules. The registered code was run unmodified, and its hash matches the registration. One exploratory condition was added after registration and declared publicly before any registered output was graded. The analyses labeled post hoc were added after review and are descriptive.

\textbf{Corrections in version 3.} Versions 1 and 2 called the two configurations the model card's benchmark settings, and the registration uses the same label. They are the authors' profiles, with sampling parameters that the card lists for its vision-language benchmarks. The settings that were run are as reported. Earlier versions also said that the edit changed 131,072 weights, which is the number it targeted, and that the compression threshold in Section 3 was fixed before any output was examined, without saying that the accuracy results were already known. They described the edit as removing one direction, although each of the two layers has its own. They did not mention the earlier results listed in Section 2, which we had not found. No registered number or reading has changed.

\section{Data and code}  
The registration, frozen code and exploratory declaration are at \url{https://osf.io/w4g7u} and its component \url{https://osf.io/3r9vq}. The per-answer outputs of all five conditions, 10,000 answers with their full generated text, finish status and token counts, are released under CC0 in the same component as \nolinkurl{wsp-check-outputs-v1.zip} (SHA-256 \nolinkurl{14a7ddc7882661c53824f06fcf796434e1e7fbb9ebc222050f079e87a9d748d1}), with the registered, exploratory and post hoc analysis outputs, the exploratory and post hoc scripts, a README and a SHA-256 manifest tying each output file to the hash recorded when its run finished. The full run took about 26 GPU-hours on one A40. The analyses added in version 3 use those outputs and the per-problem scores released by Coletti, Damien, Shechter and Ambar.

\section*{Acknowledgments}
We thank Rikiya Takehi, Jayden Teoh, Alex Zhang and Omar Khattab for releasing their code, logs and edited checkpoint, which made an outside check possible within days. A discussion of their work on the \emph{Prompt Engineering} YouTube channel raised the temperature point that became the exploratory condition. AI assistance was used to build the run scripts, search for related work and draft this report. Two rounds of review by GPT-6 (OpenAI) improved the analysis and framing of version 1. Two reviews of version 3 drafts by GPT-6.3 Astra (OpenAI) identified earlier results that we had missed and errors that are corrected here. Both models are from the same model family as GPT-6 Astra, which made the edit examined in this report. An anonymous reviewer read version 1 before its release, and a reader from outside the field, also anonymous, read a draft of version 3 for clarity. We thank Jasper de Winter for telling us about the experiment in [12] and for citing two of the later papers discussed in Section 4, and the authors of the studies there who released per-problem scores. Every number was checked against the analysis output.

\section*{References}
\begingroup\small\setlength{\parindent}{0pt}\setlength{\parskip}{4pt}
\hangindent=1.5em\hangafter=1 [1] Takehi, R., Teoh, J., Zhang, A., and Khattab, O. \emph{Sparks of Weight-Space Programming: LLMs Can Natively Read \& Write Neural Network Weights}. MIT CSAIL, 2 November 2026; updated 12 November 2026. \url{https://rikiyat.github.io/blog/weight-space-programming/}\par
\hangindent=1.5em\hangafter=1 [2] Takehi, R., et al. \emph{lm\_understand-logs}, experiment logs and code, commit \nolinkurl{4d09ba6d6a7e891dd8063974dfe81b3d78e3494f}. \url{https://github.com/RikiyaT/lm_understand-logs}\par
\hangindent=1.5em\hangafter=1 [3] Qwen Team. \emph{Qwen3.5-0.8B} model card, revision 2fc06364715b967f1860aea9cf38778875588b17. \url{https://huggingface.co/Qwen/Qwen3.5-0.8B}\par
\hangindent=1.5em\hangafter=1 [4] Ma, W., He, J., Snell, C., Griggs, T., Min, S., and Zaharia, M. 2025. ``Reasoning Models Can Be Effective Without Thinking.'' \href{https://arxiv.org/abs/2504.09858}{arXiv:2504.09858}.\par
\hangindent=1.5em\hangafter=1 [5] Cochran, T. O. 2026. ``Outside Check of the Qwen3.5-0.8B Weight-Space Edit.'' Preregistration, OSF. \url{https://doi.org/10.17605/OSF.IO/W4G7U}\par
\hangindent=1.5em\hangafter=1 [6] Coletti, J. 2026. \emph{Qwen3.5-0.8B: Astra Weight Edit}. Model card with independent benchmark, Hugging Face, 3 November 2026. \url{https://huggingface.co/JonathanColetti/Qwen3.5-0.8B-Astra-WeightEdit}\par
\hangindent=1.5em\hangafter=1 [7] hedwigai. 2026. ``Does a Weight Edit Teach Qwen3.5-0.8B Math, or Stop It Looping?'' Blog post, 3 November 2026. \url{https://www.hedwigai.com/blog/weight-edit-math-or-loops}\par
\hangindent=1.5em\hangafter=1 [8] Damien (GitHub user 1099271). 2026. \emph{exp8-loop-controls}. Repository, commit \nolinkurl{6c3d885}; first results 3 November 2026. \url{https://github.com/1099271/exp8-loop-controls}\par
\hangindent=1.5em\hangafter=1 [9] Toledo, C. 2026. ``Weight-Space Programming: The Edit Decided from Its Bytes, the Scores Re-Graded.'' Technical report, November 2026. \url{https://carlostoledo.co/reports/weight-space-programming.html}\par
\hangindent=1.5em\hangafter=1 [10] Anjum, H. 2026. \emph{weight-space-replication}. Repository, commit \nolinkurl{7f0eafa}, 5 November 2026. \url{https://github.com/Hammad-Anjum/weight-space-replication}\par
\hangindent=1.5em\hangafter=1 [11] Xu, Z. 2026. ``Closing the Loop: A Simple Rule Beats an Agent-Written Weight Edit.'' Blog post and repository, first commit \nolinkurl{1842de1}, 6 November 2026. \url{https://zichuanxu.me/blog/closing-the-loop/} and \url{https://github.com/zichuanxu/closing-the-loop}\par
\hangindent=1.5em\hangafter=1 [12] de Winter, J. 2026. ``It's the Loop, Not the Weights: Stopping a Looping 0.8B Reasoning Model Recovers Almost All of a Weight-Editing Gain on MATH-500.'' GitHub repository, commit \nolinkurl{a6bb82e}, 5 November 2026; related work added 24 December 2026. \url{https://github.com/jasperdew/its-the-loop}\par
\hangindent=1.5em\hangafter=1 [13] Hendrycks, D., Burns, C., Kadavath, S., Arora, A., Basart, S., Tang, E., Song, D., and Steinhardt, J. 2021. ``Measuring Mathematical Problem Solving With the MATH Dataset.'' NeurIPS 2021. \href{https://arxiv.org/abs/2103.03874}{arXiv:2103.03874}.\par
\hangindent=1.5em\hangafter=1 [14] Lightman, H., Kosaraju, V., Burda, Y., Edwards, H., Baker, B., Lee, T., Leike, J., Schulman, J., Sutskever, I., and Cobbe, K. 2023. ``Let's Verify Step by Step.'' \href{https://arxiv.org/abs/2305.20050}{arXiv:2305.20050}.\par
\hangindent=1.5em\hangafter=1 [15] Kydlí\v{c}ek, H. \emph{Math-Verify: Math Verification Library}, version 0.9.0. \url{https://github.com/huggingface/Math-Verify}\par
\hangindent=1.5em\hangafter=1 [16] Kwon, W., Li, Z., Zhuang, S., Sheng, Y., Zheng, L., Yu, C. H., Gonzalez, J. E., Zhang, H., and Stoica, I. 2023. ``Efficient Memory Management for Large Language Model Serving with PagedAttention.'' SOSP 2023. \href{https://arxiv.org/abs/2309.06180}{arXiv:2309.06180}.\par
\hangindent=1.5em\hangafter=1 [17] Lakens, D. 2017. ``Equivalence Tests: A Practical Primer for t Tests, Correlations, and Meta-Analyses.'' \emph{Social Psychological and Personality Science} 8 (4): 355--362. DOI \href{https://doi.org/10.1177/1948550617697177}{10.1177/1948550617697177}.\par
\hangindent=1.5em\hangafter=1 [18] Pipis, C., Garg, S., Kontonis, V., Shrivastava, V., Krishnamurthy, A., and Papailiopoulos, D. 2026. ``Wait, Wait, Wait... Why Do Reasoning Models Loop?'' In \emph{Proceedings of the 43rd International Conference on Machine Learning}, PMLR 306:98934--98964. First posted as \href{https://arxiv.org/abs/2512.12895}{arXiv:2512.12895}, December 2025.\par
\hangindent=1.5em\hangafter=1 [19] Giraldo Márquez, J. J., and Gómez, J. J. 2026. ``Decomposing the Gain: How Much of a Weight-Space Edit's Fix for Reasoning Loops Do Cheap Baselines Recover?'' Repository, commit \nolinkurl{c76b9c1}, 6 November 2026. \url{https://github.com/JKUL-png/decomposing-the-gain}\par
\hangindent=1.5em\hangafter=1 [20] Hardani, K. 2026. \emph{Weight-Space Programming mit Claude Mythos}. Research report, 7 November 2026. DOI \href{https://doi.org/10.5281/zenodo.24036187}{10.5281/zenodo.24036187}\par
\hangindent=1.5em\hangafter=1 [21] Shechter, O. 2026. ``Footprints and Loops: What Is Left of Weight-Space Programming after the Controls.'' Blog post and repository, commit \nolinkurl{085bb5e}, 22 November 2026. \url{https://github.com/OfirShechter/weight-space-programming-controls}\par
\hangindent=1.5em\hangafter=1 [22] Yang, X., Wang, Y., and Bai, H. 2026. ``Steering Out of the Loop: Does Weight-Space Programming Add Reasoning Ability?'' \href{https://arxiv.org/abs/2611.38097}{arXiv:2611.38097}.\par
\hangindent=1.5em\hangafter=1 [23] Liu, C., Chen, X., Weng, Y., Tu, F., and Manoharan, S. 2026. ``AWE-bench: Evaluating How Reliably LLM Agents Edit Language Model Weights.'' \href{https://arxiv.org/abs/2612.06726}{arXiv:2612.06726}.\par
\hangindent=1.5em\hangafter=1 [24] Ambar. 2026. ``Hand-Written Weight Edits on a Model That Cannot Stop Thinking.'' Version 1.0, Zenodo, 10 December 2026. DOI \href{https://doi.org/10.5281/zenodo.25061478}{10.5281/zenodo.25061478}.\par
\hangindent=1.5em\hangafter=1 [25] Pacifico, J. 2026. \emph{Astra6-WSP-Qwen3.5-0.8B}. Model card, Hugging Face, 10 December 2026. \url{https://huggingface.co/jpacifico/Astra6-WSP-Qwen3.5-0.8B}\par
\hangindent=1.5em\hangafter=1 [26] Syed, H. 2026. ``A Bias in Disguise: Tiny Gradient Edits Stop a Small Language Model's Thinking Loops and Complement a Frontier Model's Weight Edit.'' \href{https://arxiv.org/abs/2611.33133}{arXiv:2611.33133}.\par
\hangindent=1.5em\hangafter=1 [27] Muennighoff, N., Yang, Z., Shi, W., Li, X. L., Fei-Fei, L., Hajishirzi, H., Zettlemoyer, L., Liang, P., Candès, E., and Hashimoto, T. 2025. ``s1: Simple Test-Time Scaling.'' In \emph{Proceedings of EMNLP 2025}, 20275--20321. DOI \href{https://doi.org/10.18653/v1/2025.emnlp-main.1025}{10.18653/v1/2025.emnlp-main.1025}.\par
\hangindent=1.5em\hangafter=1 [28] Hong, S., and Jang, T. 2026. ``Beyond Loop Escape: Recurrent Horizon Truncation and the Limits of Feature Hijacking in LLM Weight-Space Editing.'' \href{https://arxiv.org/abs/2612.19633}{arXiv:2612.19633}.\par
\hangindent=1.5em\hangafter=1 [29] Halloran, J. T. 2026. ``Weight-Space Programming Doesn't Replace Thinking, But It Can Decide When to Think: Steerable Activation Nudge Decoding.'' \href{https://arxiv.org/abs/2612.35187}{arXiv:2612.35187}.\par
\hangindent=1.5em\hangafter=1 [30] Kundu, S. 2026. ``Same Fix, Different Weights: Replicating Weight-Space Programming with Claude.'' \href{https://arxiv.org/abs/2611.20953}{arXiv:2611.20953}.\par
\endgroup

\end{document}